\documentclass[conference]{IEEEtran}
\IEEEoverridecommandlockouts
\makeatletter
\newcommand{\linebreakand}{%
  \end{@IEEEauthorhalign}
  \hfill\mbox{}\par
  \mbox{}\hfill\begin{@IEEEauthorhalign}
}
\makeatother

\newcommand{\missing}[1]{\textcolor{red}{#1}}
\newcommand{\overlap}[1]{\textcolor{ForestGreen}{#1}}
\usepackage[dvipsnames]{xcolor}
\usepackage{cite}
\usepackage{amsmath,amssymb,amsfonts}
\usepackage{algorithmic}
\usepackage{graphicx}
\usepackage{textcomp}
\usepackage{xcolor}
\usepackage{booktabs}
\def\BibTeX{{\rm B\kern-.05em{\sc i\kern-.025em b}\kern-.08em
    T\kern-.1667em\lower.7ex\hbox{E}\kern-.125emX}}
\begin{document}

\title{Beyond the Cookie Theft: Topic Modelling for Stimulus-Agnostic CIU Derivation in Picture Description Tasks\\

}

\author{\IEEEauthorblockN{Fritz Peters}
\IEEEauthorblockA{\textit{School of Computer Science} \\
\textit{University of Sheffield}\\
Sheffield, UK \\
fpeters3@sheffield.ac.uk}
\and
\IEEEauthorblockN{Madhurananda Pahar}
\IEEEauthorblockA{\textit{School of Computer Science} \\
\textit{University of Sheffield}\\
Sheffield, UK \\
m.pahar@sheffield.ac.uk}
\and

\IEEEauthorblockN{Dorota Braun}
\IEEEauthorblockA{\textit{SITraN} \\
\textit{University of Sheffield}\\
Sheffield, UK \\
d.a.braun@sheffield.ac.uk}

\linebreakand

\IEEEauthorblockN{Caitlin Illingworth}
\IEEEauthorblockA{\textit{SITraN} \\
\textit{University of Sheffield}\\
Sheffield, UK \\
chillingworth1@sheffield.ac.uk}
\and
\IEEEauthorblockN{Daniel Blackburn}
\IEEEauthorblockA{\textit{SITraN} \\
\textit{University of Sheffield}\\
Sheffield, UK \\
d.blackburn@sheffield.ac.uk}
\and
\IEEEauthorblockN{Heidi Christensen}
\IEEEauthorblockA{\textit{School of Computer Science} \\
\textit{University of Sheffield}\\
Sheffield, UK \\
heidi.christensen@sheffield.ac.uk}
\thanks{For the purpose of open access, the author has applied a Creative Commons Attribution (CC BY) license to any Author Accepted Manuscript version arising.}
}

\maketitle

\begin{abstract}
Early detection of dementia is constrained by limited healthcare resources. Speech analysis from picture description tasks offers a non-invasive, scalable tool for detecting cognitive decline. However, the widely used Cookie Theft stimulus is limited by cultural bias and its reliance on manually curated Content Information Units (CIUs), which are labour-intensive to compile for new pictures. We therefore propose a stimulus-agnostic approach that derives candidate CIUs from a large corpus of normative data using topic modelling. The resulting models are used to extract CIU sequences and construct graphs representing the spatio-semantic structure of participants' descriptions. We show that the resulting graph features reproduce the diagnostic group differences obtained with an established CIU list for the Cookie Theft picture, and generalise to an alternative, more complex stimulus. These results support a stimulus-agnostic method for analysing picture description tasks, facilitating the use of more inclusive stimuli.
\end{abstract}


\section{Introduction}
Dementia describes a clinical syndrome which manifests as progressive decline in one or more cognitive domains that interferes with an individual's daily functioning. Mild Cognitive Impairment (MCI) refers to a stage between healthy ageing and dementia \cite{MCI} in which cognition is objectively impaired but daily functioning is relatively preserved \cite{DunneRossA2021MCIt}. While not all those with MCI will progress to dementia, MCI presents an increased risk to further cognitive impairment. Dementia is a major global health challenge, and its prevalence is projected to increase significantly over the next 25 years \cite{GBD}. Although early diagnosis can benefit affected individuals, their carers, and society more broadly, it remains difficult due to its dependence on clinical specialists within lengthy care pathways \cite{RasmussenJill2019AD}. This highlights the need for resource-efficient and scalable alternative approaches to detecting and monitoring cognitive decline.

Human speech is an elaborate cognitive process that engages multiple domains, including memory, attention, executive functioning, and motor execution. Hence, even subtle changes in speech production can be indicators of cognitive decline. A growing body of research has shown that automated speech analysis from connected speech has proven to be a useful and non-invasive tool for the detection of neurodegenerative diseases, including dementia and MCI \cite{DingKewen2024Sbdo, 10.1093/ageing/afaf316, SHI2023115538}. One of the most widely adopted approaches for eliciting such speech samples is the picture description (PD) task, most commonly using the Cookie Theft picture from the Boston Diagnostic Aphasia Examination \cite{goodglass_bdae_2001}. In more recent years, the use of this picture, which was first published in 1972, has become the subject of criticism: It represents outdated ``\textit{stereotypical and binary gender roles and lacks inclusive racial and ethnic representation}" \cite[p.~734]{CookieTheft_bias}. Moreover, the task was originally developed for aphasia assessment and thus may not be as effective in detecting dementia-specific deficits \cite{Forbes-McKayK.E.2005Dssl}. Hence, the continued use of this picture appears increasingly problematic. However, its widespread use in previous work and the fact that it underlies most of the very few publicly available datasets for this type of work (DementiaBank \cite{LanziAlyssaM.2023DTRP}, ADReSS \cite{ADReSS}, and PROCESS-2 \cite{pahar2026PROCESS2}) make it difficult to move on from it. As a result, the Cookie Theft picture has effectively become a benchmark, and many automated diagnostic approaches have been developed and validated for this stimulus, discouraging the adoption of alternative pictures.

This reliance on a single picture also introduces the risk of training effects during repeated task administration, such as follow-ups for monitoring cognitive decline. Using multiple pictures of varying complexity could mitigate this and help to identify more nuanced speech and cognitive deficits. More broadly, recent advances in generative AI enable the creation of images from descriptions, allowing the inclusion of personalised and culturally specific stimuli for PD tasks. Together, these considerations motivate a stimulus-agnostic framework for the evaluation of PD tasks.

While the Cookie Theft remains the most frequently used stimulus, alternative PD tasks have previously been used for speech analysis in dementia \cite{SlegersAntoine2018CSFf}. One example is a modernised version of the Cookie Theft that addresses limitations of the original image, including limited complexity, gender stereotypes, and ethnic representation \cite{Berube}. It was evaluated in people with aphasia. Another example is the Bus Stop picture, introduced by Forbes-McKay \cite{Forbes-McKayK.E.2005Dssl} and evaluated in individuals with dementia. It depicts a more complex everyday street scene with a greater number and diversity of interacting salient elements. Speech elicited from this complex picture has been shown to detect language impairments even in early stages of dementia. This highlights the feasibility of using more complex and inclusive pictures for speech-based cognitive assessments. 

One important aspect of the manual and automated evaluation of answers to the PD task concerns so called Content Information Units (CIUs), defined as salient elements of the visual scene (e.g., `Cookie' in the Cookie Theft picture). CIUs serve as a measure of semantic content in patient speech, allowing clinicians to assess the amount and type of information conveyed. This analysis relies on existing picture-specific lists of CIUs, usually derived from normative data \cite{CroisileBernard1996CSoO, YorkstonKathrynM1980AAoC}. This poses a problem for the development of novel PD pictures: A list of CIUs must first be curated, which is a labour-intensive task. 

Several studies have attempted to automate the establishment of CIU lists for the Cookie Theft stimulus using word embeddings and clustering  \cite{Yancheva_2016, Fraser_2019}. However, these approaches yield inconsistent cluster structures and often depend on prior knowledge from existing CIU lists, such as seed words or predefined cluster numbers, limiting true automation. Moreover, they have not been shown to generalise to other picture stimuli.

The development of spatio-semantic graphs has enabled a more sophisticated analysis of CIUs for detecting cognitive decline \cite{10.3389/fneur.2021.795374, NgSi-Ioi2025AEoS, peters_speechGraphs}. In this approach, answers to the PD task are represented as directed graphs. Nodes represent the individual CIUs encoded with their spatial coordinates within the image; edges represent temporal connections reflecting the order in which they were produced. These graphs capture semantic information as well as spatial organisation of an individual's narrative. 

A key challenge, however, is the automatic extraction of CIU sequences from participant speech. Previous methods have relied on matching transcripts to predefined CIU lists and manually annotated synonyms \cite{peters_speechGraphs, favaro24_odyssey}, or on automatically generated lexicons \cite{FraserKathleenC.2016LFIA}. Recently, a language model–based pipeline  has been proposed to identify CIUs automatically \cite{ng2025automatedextractionspatiosemanticgraphs}. However, it is applied to the established Cookie Theft picture rather than deriving an inventory for a new one. Developing an automated approach that establishes a CIU inventory for a given image first and then extracts CIU sequences would allow this graph-based analysis to be applied to alternative images.

To address this gap, this study proposes a stimulus-agnostic approach that derives a picture-specific CIU inventory from normative PD data, substantially reducing the manual effort previously required. We first show that spatio-semantic graph features derived from these data-driven CIUs reproduce the diagnostic group differences obtained with established, manually curated lists for the Cookie Theft picture. We then extend the framework to the more complex Bus Stop picture, and find that its graph features follow comparable patterns, providing initial evidence that the approach generalises beyond a single stimulus.

\section{Data}
The data used in this study were collected via a digital tool designed for automated remote cognitive assessment \cite{pahar2025cognospeak, pahar2025mutlimodalfusion}. Administered through a self-accessed screen-based virtual agent, the tool records spoken responses. Some people with dementia and MCI were aided to complete the assessment by family members or research nurses. All audio files were subsequently transcribed using Whisper-large \cite{Whisper_paper}. To assess transcription quality, we compared the ASR output against manually produced transcripts available for a subset of 178 recordings, each providing both a Cookie Theft and a Bus Stop response, yielding a mean WER of 18.3\% and CER of 13.1\% across both tasks. The assessment includes two picture description tasks using the Cookie Theft and the Bus Stop picture (from \cite{Forbes-McKayK.E.2005Dssl}), with the latter representing the only known dataset currently available for this image. For each picture, the participants are instructed to ``\textit{look at the picture on [their] screen, and describe it [...] in as much detail as possible}". 

Overall, this study included recordings of 952 assessments from 932 participants (accounting for time-delayed repeat assessments in the normative data). Participants were either healthy controls (HCs) or diagnosed with MCI or Dementia. From the full dataset, a normative dataset containing recordings of 600 assessments from HCs was selected. The remaining data was used as the experimental dataset. A summary of demographics and dataset information can be seen in Table~\ref{tab:demo}.

\begin{table}[b]
\centering
\caption{Participant demographics and mean response length (in words and seconds) for the Cookie Theft and Bus Stop picture description tasks.
}
\label{tab:demo}
\begin{tabular}{@{}lccccc@{}}
\toprule
                      & Normative &  & \multicolumn{3}{c}{Experimental} \\ \cmidrule(lr){2-2} \cmidrule(l){4-6} 
                      & HC        &  & HC      & MCI    & Dementia  \\ \midrule
$N$ recordings                    & 600       &  & 190     & 125    & 37        \\
Age                   & 61.9      &  & 62.3    & 72.8   & 75.8      \\
Gender (\%female)  &  34.2\%                &  & 37.9\%    & 48.8\%   & 54.1\%      \\ 
Cookie Theft (words)               & 158.6     &  & 155.2   & 153.7  & 120.1     \\
Cookie Theft (s)         & 69.4      &  & 67.9    & 78.3   & 72.3      \\
Bus Stop (words)               & 254.2     &  & 245.4   & 239.4  & 218.6     \\
Bus Stop (s)         & 102       &  & 101.2   & 112.3  & 105.8     \\ \bottomrule
\end{tabular}
\end{table}

\section{Methods}
In this study, we propose a picture-agnostic approach for deriving CIU lists that substantially reduces the manual effort required to score picture description tasks for new pictures. This makes it more feasible for future work to move beyond well-resourced stimuli such as the Cookie Theft. Instead of annotating large amounts of normative data by hand, we derive a candidate CIU list with substantially reduced manual effort. Human input is still needed to review and merge related topics and to annotate spatial coordinates for each CIU.

To validate the approach, we extract sequences of these CIUs from the transcripts and construct spatio-semantic graphs that capture the spatial and semantic organisation of a participant's response. We then compare the resulting graph features to those obtained with traditional, manually defined CIU lists and show that they follow similar patterns. We evaluate the framework on both the Cookie Theft and the Bus Stop picture to assess generalisability.

\subsection{Establishing CIUs}
We explored two approaches for establishing CIUs: a dictionary-based approach and a topic-modelling-based approach.

\textit{Dictionary-based approach.} For the dictionary-based approach, we used an existing list of 20 CIUs described by \cite{favaro24_odyssey}. In addition to the CIU labels, this list provides a set of synonyms for each CIU, which were later used for CIU extraction. This approach is inherently constrained to the Cookie Theft picture, as it relies on a predefined set of CIUs and synonyms.

\textit{Topic-modelling-based approach.}
Topic modelling is typically applied to longer text segments or whole documents in order to capture broad semantic information. Our goal, however, was to identify the more fine-grained semantic units that correspond to CIUs. Transcripts were therefore first segmented into non-overlapping chunks of five words using a sliding window. A window size of five words was chosen to preserve local semantic context while minimising the chance that a single chunk contains more than one CIU. Because this approach does not rely on an existing CIU dictionary, it was applied to both picture stimuli. Default parameters were used unless stated otherwise, and parameter choices were guided by qualitative inspection of cluster coherence.

We applied BERTopic \cite{grootendorst2022bertopic}, a topic-modelling framework that combines transformer-based embeddings, dimensionality reduction, and density-based clustering. Each chunk was first encoded into a dense semantic embedding using the pretrained SentenceTransformers model all-MiniLM-L6-v2 \cite{reimers-2019-sentence-bert}. To mitigate the effect of high-dimensional embeddings on clustering, the embeddings were reduced to five dimensions using Uniform Manifold Approximation and Projection (UMAP) with cosine distance. Hierarchical Density-Based Spatial Clustering of Applications with Noise (HDBSCAN) was then used to group semantically similar chunks, with outliers automatically labelled as noise. The minimum cluster size, which defines the number of chunks required to form a topic, was set to 100. This value was selected through qualitative inspection as a balance between resolving distinct CIUs and avoiding small, uninformative clusters.

For each cluster, BERTopic generated a topic representation using a count-based vectoriser with English stopword removal, from which the most informative unigrams and bigrams were extracted. These terms were used to describe the semantic content of each cluster, and representative chunks were retained for qualitative inspection. Finally, closely related topics were manually reviewed and merged to improve interpretability, and a small number of non-informative clusters were removed. The resulting merged topics constituted the final set of CIUs used in subsequent analyses. Unlike the dictionary-based approach, this procedure yields a picture-specific CIU set without requiring a predefined dictionary, making it applicable to previously unseen pictures.

\subsection{Automatic CIU Extraction}
\textit{Dictionary-based approach.} To extract the sequence of CIUs from each participant's response to the Cookie Theft picture task, we followed the approach outlined by \cite{peters_speechGraphs}. Transcripts were first tokenised and converted to lowercase. Each token was then matched against the list of CIUs described above, including all associated synonyms. This produced an ordered sequence of CIUs representing the order in which they were produced by the participant.

\textit{Topic-modelling-based approach.} To extract the sequence of CIUs learned from the normative data, the previously trained BERTopic model was applied in inference mode. Each transcript from the experimental dataset was split into short segments using a sliding window (size = 3, stride = 1). The window size and stride were reduced relative to training to lower the chance of missing CIUs when a segment spans more than one topic. Each segment was encoded with the same pretrained transformer model used during CIU establishment. The resulting embeddings were passed to the BERTopic model trained for the corresponding picture via its transform function, which labels each segment with the most similar learned cluster or as noise.

Because the sliding window overlaps, a single CIU mention can fall within several consecutive windows and thus be assigned the same topic label multiple times. With a window size of three, a single mention can appear in at most three consecutive segments. We therefore collapsed runs of identical consecutive labels as follows: a run of three or fewer segments was treated as a single CIU, as it can be fully explained by window overlap, whereas a run of more than three segments was treated as a repeated CIU, since such a run indicates that the topic spans a longer portion of the transcript and was produced more than once. This produced a sequence of CIUs in the order in which they appeared in the participant's response.

\subsection{Spatio-Semantic Graphs}
Following CIU sequence extraction, a spatio-semantic graph was constructed for each transcript. To do so, two-dimensional coordinates for each CIU were manually annotated on the respective picture. For the Cookie Theft picture, we followed the CIU locations reported in \cite{NgSi-Ioi2025AEoS}. For the additional CIUs generated by the topic-modelling-based approach and for all CIUs in the Bus Stop picture, coordinates were annotated by the author by visual reference to the picture. CIUs that did not correspond to a discrete location (e.g., global descriptors such as `house' in the Cookie Theft picture) were dropped from the sequence, as assigning them an arbitrary coordinate would introduce spurious spatial information rather than reflect where the participant was actually attending.

Subsequently, a graph representing the order in which the CIUs were named was constructed for each participant, following the approach outlined by \cite{NgSi-Ioi2025AEoS, peters_speechGraphs}. The NetworkX toolkit \cite{SciPyProceedings_11} was used to construct a directed graph in which nodes represent identified CIUs, encoded by their locations in the picture. Edges were temporal connections between consecutively named CIUs. Their lengths were determined by the Euclidean distances between CIU locations.  From each graph, a set of established spatio-semantic graph features was extracted  (see \cite{10.3389/fneur.2021.795374} for a description). 

\subsection{Statistical Analysis}
A statistical analysis was conducted to evaluate group differences across the spatio-semantic graph features. Shapiro-Wilk testing revealed that the majority of features did not meet the assumption of normality. Hence, a non-parametric test for multi-group comparison was employed (Kruskal-Wallis test). Bonferroni correction was applied to all analyses to account for multiple comparisons. The analysis was implemented in R 4.5.0 \cite{R_software} using the rstatix package \cite{rstatix}. 

\section{Results}
We evaluate the proposed approach by (1) comparing the automatically extracted CIUs for the Cookie Theft picture against an established list, (2) qualitatively inspecting the CIUs uncovered for the Bus Stop picture to assess generalisability, and (3) statistically analysing the spatio-semantic graph features to test whether they show similar patterns across extraction approaches and stimuli.

\subsection{Cookie Theft - Derived CIUs}
The topic-modelling-based approach yielded 30 CIUs for the Cookie Theft picture (Table~\ref{tab:CTD_CIU}). Of the 20 CIUs in the predefined dictionary of \cite{favaro24_odyssey}, 17 were recovered as distinct topics. This indicates that the data-driven approach reconstructs the majority of a manually curated list with minimal supervision. Beyond this, the approach uncovered 13 CIUs not in the dictionary. These fall into several interpretable groups: concrete objects, such as the running tap, the apron, and the cups; descriptive and setting information, such as the worktop, the floor, and the outdoor scene visible through the window; inferential and affective content, such as the children laughing and the accident unfolding. The latter group is particularly interesting because it reflects whether a speaker simply names objects in the scene or interprets them.

The three dictionary CIUs not recovered as separate topics were, in most cases, included in broader ones rather than omitted: \textit{overflow} was included in the water topic (topic~0) and \textit{dishcloth} in the plate and cloth topic (topic~19). Only the dictionary CIU describing the act of stealing was missed entirely. 

\subsection{Bus Stop - Derived CIUs}
For the Bus Stop picture, our approach uncovered a larger set of 45 CIUs, which reflects the greater visual complexity of the scene. This stimulus allows participants to identify more of the visual content spanning traffic (the bus, cars, a cyclist, the junction), weather (rain, clouds, sky), commercial aspects (shop fronts, advertisement, the employment agency), and dynamic events (a child running, a bus overtaking). The range of uncovered topics illustrates the value of the approach for stimuli that are visually richer than the Cookie Theft and for which no curated CIU list exists. The unsupervised nature of the method does, however, introduce limitations. For the more complex Bus Stop picture, a single concept is occasionally split across topics (e.g., the dog in topics~12 and~19, or the girl in topics~20 and~39). Such cases highlight the importance of the lightweight manual review step, in which redundant topics can be merged and incoherent ones removed. 

\begin{table}[]
\centering
\footnotesize
\caption{Topic modelling-derived CIUs from normative data for both pictures. 
Green indicates overlap with the predefined dictionary for Cookie Theft; red indicates dictionary CIUs not recovered by BERTopic.}
\label{tab:CTD_CIU}
\begin{tabular}{p{0.925\linewidth}}
\toprule

\textbf{Cookie Theft:} \\

\overlap{\textbf{(0)} water, overflowing, puddle};
\overlap{\textbf{(1)} stool, tipping, threelegged};
\overlap{\textbf{(2)} garden, path, tree};
\textbf{(3)} shoes, wearing, dress;
\overlap{\textbf{(4)} cookies, cookie, biscuits};
\overlap{\textbf{(5)} jar, cookie, lid};
\overlap{\textbf{(6)} cupboard, cupboards, shelf};
\overlap{\textbf{(7)} window, open, windows};
\overlap{\textbf{(8)} mother, woman, lady};
\overlap{\textbf{(9)} kitchen, counter, family};
\overlap{\textbf{(10)} fall, falling, hes};
\textbf{(11)} children, kids, son;
\overlap{\textbf{(12)} sister, girl, brother};
\overlap{\textbf{(13)} boy, young, child};
\overlap{\textbf{(14)} washing, drying, washed};
\overlap{\textbf{(15)} dishes, dish, drying};
\overlap{\textbf{(16)} sink, draining, board};
\overlap{\textbf{(17)} curtains, window, tied};
\textbf{(18)} floor, sitting, shes;
\overlap{\textbf{(19)} plate, plates, cloth};
\textbf{(20)} house, building, room;
\textbf{(21)} tap, taps, running;
\textbf{(22)} open, lid, handles;
\textbf{(23)} apron, crockery, wearing;
\textbf{(24)} hair, short, length;
\textbf{(25)} cups, cup, couple;
\textbf{(26)} laughing, giggling, smile;
\textbf{(27)} accident, accidents, disaster;
\textbf{(28)} surface, worktop, work;
\textbf{(29)} outside, day, summer;
\missing{\textbf{(30)} Steal; \textbf{(31)} Dishcloth; \textbf{(32)} Overflow}.\\
\midrule
\textbf{Bus Stop:} \\
\textbf{(0)} road, street, cross;
\textbf{(1)} bus, doubledecker, decker;
\textbf{(2)} car, turning, driver;
\textbf{(3)} bicycle, bike, cyclist;
\textbf{(4)} building, buildings, houses;
\textbf{(5)} windows, window, windowsill;
\textbf{(6)} cleaner, cleaning, window;
\textbf{(7)} ladder, cleaning, foot;
\textbf{(8)} table, sitting, people;
\textbf{(9)} cafe, outside, sitting;
\textbf{(10)} shop, shops, flats;
\textbf{(11)} parcels, boxes, packages;
\textbf{(12)} dog, walking, leash;
\textbf{(13)} rain, raining, cloud;
\textbf{(14)} boy, child, little;
\textbf{(15)} corner, round, coming;
\textbf{(16)} woman, lady, holding;
\textbf{(17)} agency, ajax, employment;
\textbf{(18)} cloud, sky, dark;
\textbf{(19)} barking, dog, dogs;
\textbf{(20)} running, girl, catch;
\textbf{(21)} stop, bus, stopped;
\textbf{(22)} trees, fence, park;
\textbf{(23)} pavement, pavements, outside;
\textbf{(24)} coffee, cup, tea;
\textbf{(25)} floor, ground, second;
\textbf{(26)} people, couple, having;
\textbf{(27)} ice, cream, lollies;
\textbf{(28)} scene, street, urban;
\textbf{(29)} drink, eat, drinking;
\textbf{(30)} adverts, advertising, advertisements;
\textbf{(31)} banana, skin, peel;
\textbf{(32)} junction, tjunction, section;
\textbf{(33)} overtaking, bus, overtaken;
\textbf{(34)} bucket, water, sponge;
\textbf{(35)} centre, town, center;
\textbf{(36)} turning, left, turn;
\textbf{(37)} man, guy, gentleman;
\textbf{(38)} posters, wall, poster;
\textbf{(39)} girl, little, young;
\textbf{(40)} handbag, bag, ladys;
\textbf{(41)} sky, horizon, looks;
\textbf{(42)} foot, got, leg;
\textbf{(43)} town, city, area;
\textbf{(44)} wall, walls, building.
\\
\bottomrule
\end{tabular}
\vspace{-4mm}
\end{table}

\begin{table*}[]
    \centering
    \footnotesize
    \caption{Graph feature statistics and significance across datasets. Asterisks indicate group differences from Kruskal--Wallis tests (* $p<.05$, ** $p<.01$, *** $p<.001$). Image dimensions: Cookie Theft (850 x 592); Bus Stop (2118 x 1552).}
    \label{tab:results}
    \setlength{\tabcolsep}{5pt}

    \begin{tabular}{@{}l|cccc|cccc|cccc@{}}
    \toprule
     & \multicolumn{4}{c|}{Cookie Theft -- Dictionary} &  \multicolumn{4}{c|}{Cookie Theft -- Topic} & \multicolumn{4}{c}{Bus Stop -- Topic} \\ 
    \cmidrule(l){2-13} 
                  Graph feature& HC & MCI & Dem. &  sig. & HC & MCI & Dem. &  sig & HC & MCI & Dem. &  sig. \\ \midrule

Avg. X      & 435.66 & 429.62 & 419.34 &  & 429.12 & 428.90 & 417.94 &  & 951.24 & 958.34 & 980.00 &  \\
StDev. X    & 199.90 & 196.47 & 186.71 &  & 204.81 & 203.33 & 203.83 &  & 456.00 & 453.72 & 454.78 &  \\
Avg. Y      & 332.22 & 334.58 & 324.55 &  & 320.74 & 319.41 & 310.41 &  & 731.77 & 728.96 & 710.00 &  \\
StDev. Y    & 113.86 & 112.47 & 108.48 &  & 106.54 & 105.04 & 100.67 &  & 310.02 & 304.44 & 297.55 &  \\

Total path dist. (TPD) 
            & 3697.61 & 3839.96 & 3022.87 & 
            & 4559.52 & 4544.68 & 3780.83 & 
            & 17008.02 & 16342.18 & 14643.09 &  \\

TPD/Unique nodes
            & 250.55 & 284.52 & 257.37 & 
            & 275.45 & 295.72 & 273.06 & 
            & 730.08 & 790.64 & 788.28 &  \\

Self cycles
            & \textbf{2.81} & \textbf{2.33} & \textbf{1.62} & *
            & \textbf{4.80} & \textbf{4.09} & \textbf{3.19} & *
            & \textbf{8.26} & \textbf{7.14} & \textbf{6.73} & * \\

Cycles
            & 10.03 & 9.74 & 6.92 & 
            & \textbf{13.94} & \textbf{13.37} & \textbf{9.41} & *
            & \textbf{24.98} & \textbf{22.30} & \textbf{20.00} & * \\

Nodes
            & \textbf{24.64} & \textbf{22.94} & \textbf{18.41} & **
            & \textbf{30.21} & \textbf{28.15} & \textbf{22.73} & **
            & \textbf{47.55} & \textbf{42.13} & \textbf{37.87} & ** \\

Unique nodes
            & \textbf{14.61} & \textbf{13.19} & \textbf{11.49} & ***
            & \textbf{16.27} & \textbf{14.78} & \textbf{13.32} & ***
            & \textbf{22.57} & \textbf{19.82} & \textbf{17.87} & *** \\

Self cycles (quadrant)
            & \textbf{12.62} & \textbf{10.80} & \textbf{8.68} & ***
            & \textbf{15.58} & \textbf{14.22} & \textbf{11.22} & **
            & \textbf{29.15} & \textbf{24.38} & \textbf{22.51} & *** \\

Cross ratio (quadrant)
            & \textbf{0.96} & \textbf{1.26} & \textbf{1.22} & ***
            & 0.94 & 1.04 & 1.10 & 
            & \textbf{0.63} & \textbf{0.77} & \textbf{0.74} & ** \\

\bottomrule
    \end{tabular}
\end{table*}

\subsection{Spatio-Semantic Graphs}
\begin{figure}[]
    \centering
    \includegraphics[width=0.95\linewidth]{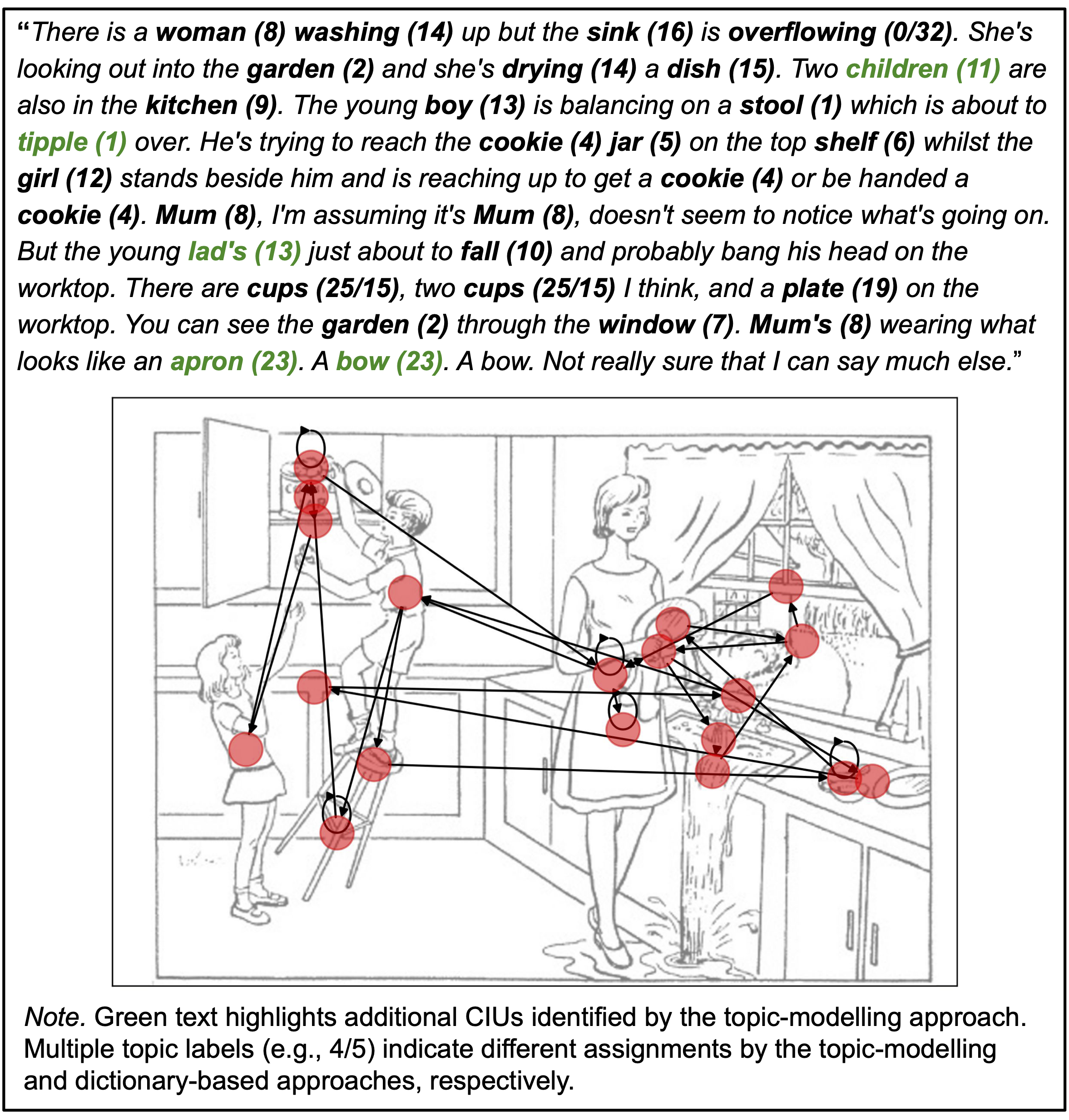}
    \caption{CIU-highlighted transcript and spatio-semantic graph for an HC response to the Cookie Theft picture.
    }
    \label{fig:CookieTheft}
\end{figure}

\begin{figure}[]
    \centering
    \includegraphics[width=0.95\linewidth]{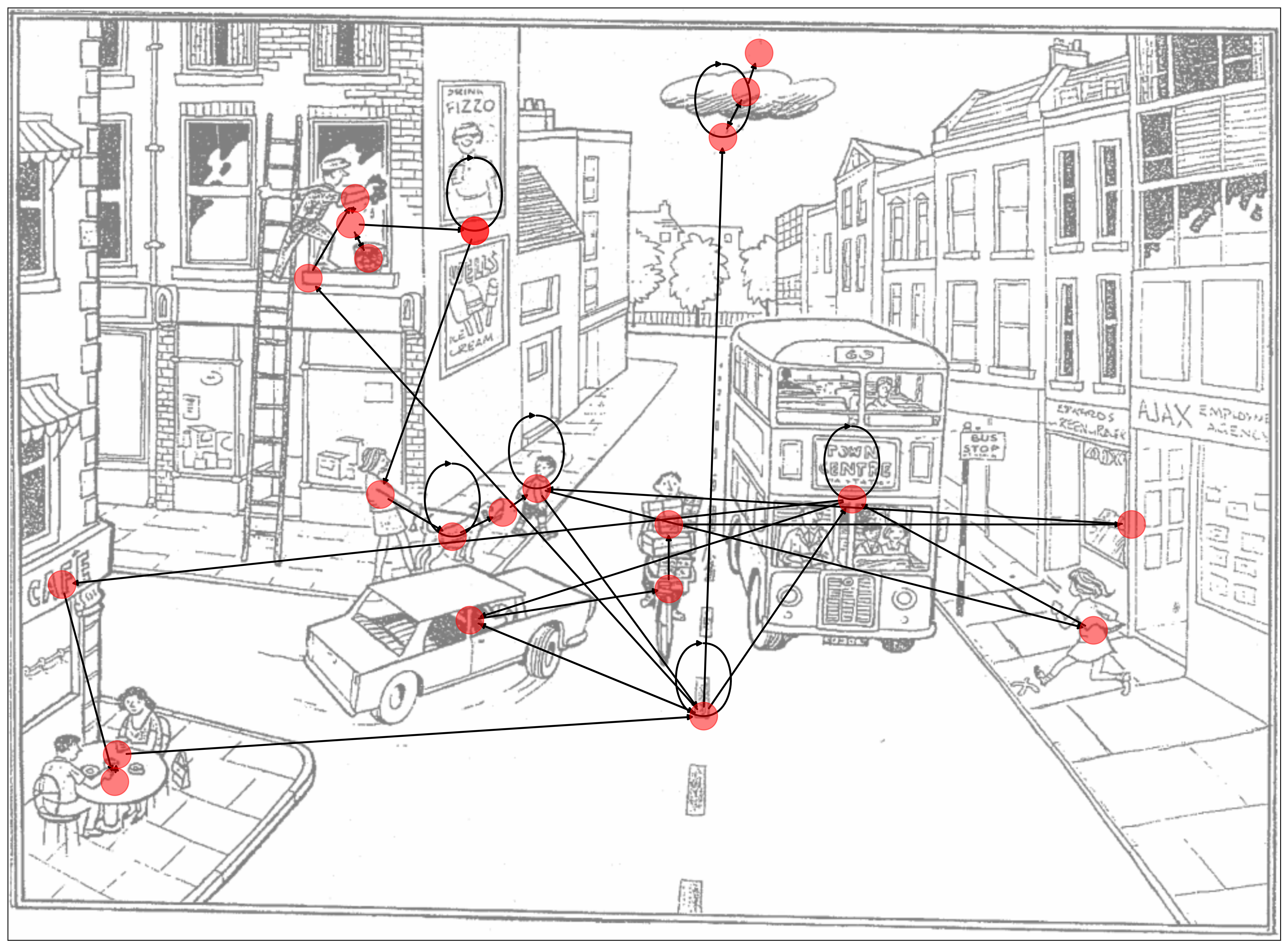}
    \caption{Spatio-semantic graph for an HC response to the Bus Stop picture.}
    \label{fig:BusStop}
\end{figure}

A comparison of the two approaches for an example answer to the Cookie Theft picture is shown in Fig.~\ref{fig:CookieTheft}. The topic modelling based approach captures additional CIUs that are not detected by the dictionary based method. For example, ‘tipple over’ is correctly assigned to CIU-1. It also successfully identifies the word ‘lad’ as CIU-13 corresponding to ‘boy,’ which the dictionary based approach misses. Notably, ‘lad’ is a term predominantly used in British English, illustrating the advantage of the topic modelling approach in handling regional or non-standard vocabulary. Overall, this demonstrates the robustness of the topic modelling method, particularly its ability to assign words not present in the predefined dictionary to appropriate CIUs. An example spatio-semantic graph for a participant’s response to the Bus Stop picture is presented in Fig.~\ref{fig:BusStop}, showing that the topic modelling approach allows for these graphs to be constructed for novel pictures without a predefined CIU list.

The Kruskal-Wallis tests conducted as part of the statistical analysis revealed several graph features showing significant group differences across the different pictures and approaches (Table~\ref{tab:results}). Comparing the two approaches for the Cookie Theft picture indicates substantial overlap in the features identified as significant, supporting the validity of the topic modelling based method. Moreover, the mean values of these features show similar patterns across groups for both approaches. For instance, the number of nodes and unique nodes both decrease from HC to MCI to Dementia. This aligns with the expectation that cognitive decline is accompanied by reduced output and fewer distinct aspects of the picture being identified. For the Bus Stop picture, the topic modelling approach identifies the same core features as significant, with group means following comparable patterns. These results suggest that applying the topic modelling based CIU extraction to an alternative picture produces findings consistent with those obtained using the standard Cookie Theft picture and pre-defined scoring. This provides evidence for the robustness and generalisability of our approach to this additional stimulus.

\section{Conclusion and Future Work}
This study presents a stimulus-agnostic approach that substantially reduces the manual effort required to derive CIU lists from normative PD data and then extracts CIU sequences from transcripts to construct spatio-semantic graphs. We show that a topic modelling approach generates a comprehensive CIU list largely overlapping with established resources while also capturing additional information and being less vulnerable to regionally varied speech. Graph features derived from these automatically generated CIUs closely match those obtained using dictionary-based methods for the Cookie Theft picture. Importantly, the proposed approach extends to the Bus Stop picture, producing a coherent list of CIUs and replicating feature patterns established for the Cookie Theft, providing initial evidence of generalisability beyond a single stimulus. This reduces the reliance on manually curated, stimulus-specific resources and increases inclusivity by moving beyond the culturally specific and socially outdated Cookie Theft. 

A number of directions remain open for future work: Constructing manually annotated CIU sequences for the transcripts in our dataset would provide a gold standard. This would allow the accuracy of the two extraction approaches to be quantified directly, rather than inferred from their qualitative inspection and agreement on graph features as we do here. Our evaluation also focuses on one additional picture and a single dataset, and extending it to further stimuli and external cohorts would strengthen the evidence for generalisability. The pipeline could be developed further by automating the few steps that still require human input, such as the spatial annotation of CIUs, and by exploring whether LLM-generated descriptions could supplement scarce normative data. Evaluating the two pipelines on a downstream classification task is a natural next step towards clinical application.

Overall, our approach offers a scalable, stimulus-agnostic method for evaluating PD tasks, an important step towards the use of more inclusive and varied stimuli for the detection of dementia.

\section{Acknowledgment}
This work was supported by the UKRI AI Centre for Doctoral Training in Speech and Language Technologies (SLT) and their Applications funded by UK Research and Innovation [grant number EP/S023062/1]. For the purpose of open access, the author has applied a Creative Commons Attribution (CC BY) licence to any Author Accepted Manuscript version arising.

Data was collected funded by NIHR i4i (Award ID 202911) and carried out at the National Institute for Health and Care Research (NIHR) Sheffield Biomedical Research Centre (BRC). The views expressed are those of the authors and not necessarily those of the NIHR i4i, the NIHR, or the Department of Health and Social Care.

\section{Generative AI Use Disclosure}
Generative AI tools were used solely for language proofing.

\bibliographystyle{IEEEtran}
\bibliography{references}

\end{document}